\pdfoutput=1
\documentclass[11pt]{article}
\usepackage[a4paper,margin=2.5cm]{geometry}
\usepackage[T1]{fontenc}
\usepackage{lmodern}
\usepackage{amsmath,amssymb}
\usepackage{graphicx}
\usepackage{booktabs}
\usepackage{tabularx}
\usepackage{caption}
\usepackage[hidelinks]{hyperref}
\usepackage{enumitem}
\usepackage{microtype}
\setlist{nosep,leftmargin=*}
\newcommand{\astra}{GPT-6 Astra}
\newcommand{\istN}{19{,}435}
\newcommand{\istCountries}{36}
\newcommand{\istHospitals}{466}
\newcommand{\istMissingAF}{984}
\newcommand{\istMissingHep}{344}
\newcommand{\nTrain}{11{,}749}
\newcommand{\nTest}{7{,}686}
\newcommand{\nTestSix}{7{,}578}
\newcommand{\nTestFourteen}{7{,}684}
\newcommand{\freezeCommit}{commit \texttt{74dc1b9}}
\newcommand{\freezeTime}{9 November 2026, 13:04 UTC+8}
\newcommand{\validRuns}{113}
\newcommand{\mainRuns}{41}
\newcommand{\novelRuns}{42}
\newcommand{\namedRuns}{25}
\newcommand{\cLlmDD}{0.788}
\newcommand{\cLlmDDCi}{0.778--0.798}
\newcommand{\oeLlmDD}{0.98}
\newcommand{\slopeLlmDD}{0.96}
\newcommand{\iciLlmDD}{0.014}
\newcommand{\cDataDD}{0.794}
\newcommand{\cDataDDCi}{0.783--0.804}
\newcommand{\oeDataDD}{0.98}
\newcommand{\slopeDataDD}{0.97}
\newcommand{\iciDataDD}{0.012}
\newcommand{\cTrialDD}{0.780}

\newcommand{\diffTrialDD}{+0.008}
\newcommand{\diffTrialDDCi}{0.004 to 0.011}
\newcommand{\diffGbmDD}{$-$0.004}
\newcommand{\diffGbmDDCi}{$-$0.008 to $-$0.001}
\newcommand{\nTrainKnownDD}{11{,}707}
\newcommand{\diffDD}{$-$0.006}
\newcommand{\diffDDCi}{$-$0.009 to $-$0.002}
\newcommand{\eventsDD}{4{,}658}
\newcommand{\rateDD}{61.5}
\newcommand{\worthCDD}{1{,}912}
\newcommand{\worthCDDCi}{1{,}102--5{,}925}
\newcommand{\worthLlDD}{2{,}315}
\newcommand{\worthLlDDCi}{1{,}295--6{,}210}
\newcommand{\worthSlDD}{1{,}878}
\newcommand{\worthSlDDCi}{640--8{,}960}
\newcommand{\worthNbDD}{2{,}111}
\newcommand{\worthNbDDCi}{964--9{,}696}
\newcommand{\worthSplCDD}{1{,}290}
\newcommand{\worthSplCDDCi}{790--2{,}404}
\newcommand{\worthSplLlDD}{1{,}439}
\newcommand{\worthSplLlDDCi}{935--2{,}718}

\newcommand{\cLlmSix}{0.795}

\newcommand{\oeLlmSix}{0.95}
\newcommand{\slopeLlmSix}{0.92}

\newcommand{\cDataSix}{0.794}

\newcommand{\nTrainKnownSix}{11{,}707}
\newcommand{\diffSix}{0.000}
\newcommand{\diffSixCi}{$-$0.002 to 0.003}

\newcommand{\worthSplCSix}{10{,}450}

\newcommand{\cLlmFourteen}{0.805}

\newcommand{\oeLlmFourteen}{0.92}
\newcommand{\slopeLlmFourteen}{0.87}

\newcommand{\cDataFourteen}{0.810}

\newcommand{\diffFourteen}{$-$0.005}
\newcommand{\diffFourteenCi}{$-$0.010 to 0.000}

\newcommand{\diffDDBoot}{$-$0.009 to $-$0.002}
\newcommand{\singleMainMedian}{0.787}
\newcommand{\singleMainMin}{0.785}
\newcommand{\singleMainMax}{0.789}
\newcommand{\corrMainMedian}{0.993}

\newcommand{\corrLlmTrial}{0.967}
\newcommand{\corrLlmData}{0.969}

\newcommand{\namedMinusMain}{0.000}
\newcommand{\namedMinusMainCi}{$-$0.001 to 0.000}
\newcommand{\corrNamedMain}{1.000}
\newcommand{\trLlm}{0.785}
\newcommand{\trLlmCi}{0.765 to 0.803}
\newcommand{\trLlmPi}{0.729 to 0.831}
\newcommand{\trData}{0.782}
\newcommand{\trDataCi}{0.763 to 0.801}

\newcommand{\trDiff}{0.002}
\newcommand{\trDiffCi}{$-$0.001 to 0.006}

\newcommand{\trK}{19}
\newcommand{\expDD}{0.63}
\newcommand{\expSix}{0.22}
\newcommand{\expFourteen}{0.09}
\newcommand{\istNamedMain}{6}
\newcommand{\istNamedNovel}{1}
\newcommand{\localOeHundred}{1.00}
\newcommand{\localOeHundredRange}{0.89--1.15}
\newcommand{\checksPassed}{all}
\newcommand{\runMinutes}{13}
\newcommand{\recallRuns}{5}

\newcommand{\dataTwentyFive}{0.704}
\newcommand{\kdTwentyFive}{0.747}
\newcommand{\kdTwentyFiveTight}{0.779}
\newcommand{\kdAll}{0.793}
\newcommand{\avgOne}{0.787}
\newcommand{\avgTwentyFive}{0.788}
\newcommand{\formTerms}{25}
\newcommand{\formTermsRange}{22--27}
\newcommand{\formHinges}{4}
\newcommand{\formHingesRange}{2--5}
\newcommand{\formInputs}{22}
\newcommand{\formInputsRange}{19--23}
\newcommand{\formInteractionRuns}{11}
\newcommand{\nbGapDD}{0.011}
\newcommand{\nbGapSix}{0.005}
\newcommand{\nbGapFourteen}{0.004}
\newcommand{\localOeFourteenHundredRange}{0.61--2.22}
\newcommand{\localOeFourteenTwoHundredRange}{0.74--1.64}
\newcommand{\oeTacsFourteen}{0.80}
\newcommand{\oeTacsFourteenData}{0.94}
\newcommand{\sgGapLow}{0.006}
\newcommand{\sgGapHigh}{0.010}
\newcommand{\sgOeLow}{0.97}
\newcommand{\sgOeHigh}{0.99}
\newcommand{\sgAboveTrial}{each}
\newcommand{\cAllDD}{0.788}

\newcommand{\diffAstraAllDD}{$-$0.0001}

\newcommand{\cGptDD}{0.789}
\newcommand{\cGptDDCi}{0.778--0.799}
\newcommand{\diffDataGptDD}{$-$0.005}
\newcommand{\diffDataGptDDCi}{$-$0.008 to $-$0.002}

\newcommand{\slopeGptDD}{0.92}
\newcommand{\worthGptCDD}{2{,}332}
\newcommand{\worthGptCDDCi}{1{,}194--6{,}204}
\newcommand{\worthSplGptCDD}{1{,}420}
\newcommand{\worthSplGptCDDCi}{931--3{,}056}
\newcommand{\cGemDD}{0.789}
\newcommand{\cGemDDCi}{0.779--0.799}
\newcommand{\diffDataGemDD}{$-$0.005}
\newcommand{\diffDataGemDDCi}{$-$0.008 to $-$0.002}

\newcommand{\oeGemDD}{0.99}

\newcommand{\worthGemCDD}{2{,}610}
\newcommand{\worthGemCDDCi}{1{,}316--8{,}647}
\newcommand{\worthSplGemCDD}{1{,}500}
\newcommand{\worthSplGemCDDCi}{982--3{,}202}

\newcommand{\slopeGptSix}{0.84}

\newcommand{\oeGemSix}{0.99}

\newcommand{\slopeGptFourteen}{0.78}

\newcommand{\oeGemFourteen}{1.00}

\newcommand{\checksGptText}{124 of the 125}
\newcommand{\runMinutesGpt}{13}
\newcommand{\corrGptMedian}{0.997}

\newcommand{\corrGptTrial}{0.973}
\newcommand{\corrGptData}{0.974}
\newcommand{\corrGptAstra}{0.994}

\newcommand{\expGptDD}{0.63}
\newcommand{\expGptSix}{0.22}
\newcommand{\expGptFourteen}{0.09}
\newcommand{\istNamedGptMain}{1}

\newcommand{\trDiffGpt}{0.002}
\newcommand{\trDiffGptCi}{$-$0.001 to 0.005}

\newcommand{\checksGemText}{all 125}
\newcommand{\runMinutesGem}{15}
\newcommand{\corrGemMedian}{0.992}

\newcommand{\corrGemTrial}{0.967}
\newcommand{\corrGemData}{0.972}
\newcommand{\corrGemAstra}{0.995}

\newcommand{\istNamedGemMain}{46}

\newcommand{\trDiffGem}{0.002}
\newcommand{\trDiffGemCi}{$-$0.002 to 0.005}
\newcommand{\recallFamText}{Neither family recalled a model fitted to IST data in any of its recall runs}
\newcommand{\harnessMain}{5}
\newcommand{\harnessNovel}{4}
\newcommand{\harnessNamed}{3}
\newcommand{\harnessRuns}{12}
\newcommand{\allMainRuns}{50}

\hypersetup{pdftitle={Clinical prediction models written by a large language model without patient data: a frozen evaluation in the International Stroke Trial},pdfauthor={Zhiyu Liu, Xinyu Yang}}

\title{Clinical prediction models written by a large language model without patient data: a frozen evaluation in the International Stroke Trial}
\author{Zhiyu Liu\textsuperscript{1} \qquad Xinyu Yang\textsuperscript{2,*}\\[6pt]
{\small \textsuperscript{1}Tianjin Medical University, Tianjin, China; \href{mailto:07eb1f@gmail.com}{07eb1f@gmail.com}}\\
{\small \textsuperscript{2}Tianjin Medical University General Hospital, Tianjin, China; \href{mailto:yangxinyu@tmu.edu.cn}{yangxinyu@tmu.edu.cn}}\\
{\small \textsuperscript{*}Corresponding author}}
\date{December 2026}

\begin{document}
\maketitle

\begin{abstract}
\noindent Clinical prediction models are fitted to patient data, yet much of what they encode is published knowledge. We asked whether a frontier large language model (LLM) can write a complete prediction model from the definitions of the population, outcomes and inputs alone, without seeing any patient. \astra{} wrote logistic models for death or dependency at 6 months, death at 6 months and death at 14 days after acute ischaemic stroke from 25 variables recorded at randomisation in the International Stroke Trial; \validRuns{} runs were frozen in version control before any outcome was read. In \nTestSix{} patients randomised later, the mean of \mainRuns{} runs reached a C statistic of \cLlmDD{} for death or dependency, against \cDataDD{} for a logistic regression fitted to \nTrainKnownDD{} earlier patients (difference \diffDD{}, 95\% CI \diffDDCi{}; non-inferior with a margin of 0.03) and \cTrialDD{} for the trial's own prognostic model, and it was well calibrated (observed/expected \oeLlmDD{}, slope \slopeLlmDD{}). Linear models fitted to subsets needed \worthCDD{} patients (95\% CI \worthCDDCi{}) to match its C statistic, models with splines \worthSplCDD{} (\worthSplCDDCi{}; post hoc), and for death at 6 months nearly the whole training set. Single runs agreed closely (median correlation between runs \corrMainMedian{}), and the written model transported across \trK{} country groups as well as models refitted without each country. Two further LLMs (GPT-6.2 Astra, Gemini 4 Neon), registered and run later with the same prompts, reached C statistics of \cGptDD{} and \cGemDD{}. The LLM recalled no model fitted to these data, but it recognised the trial and took its expected outcome rates from the published results; this public dataset is therefore a favourable test, and elsewhere the level of risk will need local updating. Writing a prediction model from knowledge alone, freezing it and validating it is a practical route where data are scarce; tests on data that have never been public are needed next.
\end{abstract}

\section{Introduction}

Clinical prediction models are built from data: a cohort is assembled, outcomes are followed up, and coefficients are estimated. Where data are scarce, as in small hospitals, new services or rare conditions, models are either not built or are overfitted \cite{riley2020}. Yet much of what such a model must contain, which factors raise risk, roughly by how much, and how common the outcome is, has already been published, and frontier large language models (LLMs) encode a great deal of this medical knowledge \cite{singhal2023}.

Two ways of using that knowledge have been explored. In the first, the LLM informs a model that is still fitted to data: it supplies prior distributions for the coefficients \cite{capstick2025,selby2025,riegler2025}, selects the inputs \cite{jeong2025}, or proposes candidate rules that data then test and select \cite{ruhrberg2026}. In the second, each patient's record is given to the LLM, which returns a prediction \cite{han2024,brown2025,zhu2026}; the model then stays inside the LLM, cannot be inspected or reproduced exactly, and patient data must be shared with it. A clinical risk score assembled with an LLM's help from the literature has been validated in one centre, with clinicians adjusting the weights \cite{khalsa2026}, and recent weight-space programming work has asked LLMs or coding agents to generate classifier or network weights directly without training examples \cite{lindholz2026,yuan2026}.

We study this third route for clinical prognosis, which we call writing a prediction model: in a single tool-free call, the LLM receives only the definitions of the population, the outcomes and the inputs, and writes a complete, explicit regression model, every coefficient stated, without seeing any patient. The written model can be checked by anyone, run locally without sending patient data anywhere, frozen before any outcome is seen, and validated like any other published model. The question is whether such a model can stand next to models fitted to patients, and if so, how many patients its knowledge is worth.

We tested this on the International Stroke Trial database, a public dataset of 19,435 patients with acute ischaemic stroke from 36 countries \cite{ist1997,sandercock2011}. Our contributions are:
\begin{itemize}
\item a procedure for writing prediction models with an LLM from variable definitions alone, with a fixed prompt template, many independent runs, averaging on the log-odds scale and checks that need no outcome data;
\item a protocol that keeps outcome data out of the model: no prompt is tuned on any outcome, the written models are frozen in version control before any outcome is read, and every pre-specified way of writing is reported;
\item the worth of a written model in patients: the training-set size at which models fitted to data reach it, for discrimination, calibration, overall accuracy and net benefit;
\item checks for recitation of a public dataset: the same prompt with and without the dataset's name, a request to recall published models fitted to it, comparison with the trial's own prognostic model, and the outcome rates the LLM expects;
\item evidence from a public, well-studied trial (\istN{} patients, of whom the \nTest{} randomised last formed the test set) that a model written this way was non-inferior to a model fitted to \nTrainKnownDD{} earlier patients, outperformed the trial's own prognostic model, was well calibrated, transported across countries, and was worth about \worthSplCDD{} to \worthCDD{} training patients;
\item evidence that this is not peculiar to one LLM: a newer model from the same developer and a model from another developer, run with the same prompts under a plan registered before their runs, wrote models that discriminated almost identically.
\end{itemize}

\section{Related work}

\paragraph{Knowledge as priors or features.} AutoElicit elicits priors for the coefficients of linear predictive models from LLMs and combines them with data, reaching a given accuracy with fewer labels \cite{capstick2025}; related work retrieves quantitative knowledge for priors and imputation \cite{selby2025} or suggests priors for Bayesian regression \cite{riegler2025}, and LLM-elicited coefficients have served as shrinkage targets for regularised regression, with their strength chosen by cross-validation \cite{langseth2026}. This shrinkage approach was recently tested across ten public clinical outcomes and a carotid plaque cohort, where calibration, clinical utility and transportability remained unestablished \cite{plonski2026}, and a controlled audit of LLM-elicited priors for small-sample Bayesian regression found highly correlated errors across draws and providers and showed that tuning prior scale on data reduces harm \cite{zou2026}. LLM-Select chooses inputs from their names alone, as well as data-driven selection \cite{jeong2025}. AgentScore uses LLM agents to propose candidate rules that are then tested and selected on data to form clinical scores \cite{ruhrberg2026}. In all of these the final model is fitted to data. We evaluate the model written from knowledge alone, and we include knowledge plus data as a comparator.

\paragraph{LLMs as predictors.} Serialising each record as text lets an LLM classify tabular data with few or no labelled examples \cite{hegselmann2023}. When LLMs predict clinical outcomes from individual records, the evidence is mixed: GPT-4 approached established scores for cardiovascular risk \cite{han2024}, LLMs were less effective than locally trained models on clinical prediction tasks \cite{brown2025}, and a large comparison found specialised models better when data are plentiful and frontier LLMs often better in zero-shot settings when data are scarce \cite{zhu2026}. These approaches send each patient's record to the LLM and leave no inspectable model.

\paragraph{Knowledge-based scores.} A point-based risk calculator for surgical site infection after spine surgery was developed with GPT-4's help from the literature, with clinicians adjusting the weights, and validated retrospectively in one centre \cite{khalsa2026}. LLMs have also written the weights of small medical image classifiers from medical knowledge alone, performing above chance but below training on 256 labelled images \cite{lindholz2026}. More recently, coding agents in BioWSP wrote neural-network or linear weights across 74 biomedical tasks without training examples and estimated sample equivalents for 16 tasks \cite{yuan2026}; in a post-cutoff comparison on non-clinical tabular tasks with 32 training rows, LLM-written neural weights matched TabPFN but did not outperform simpler rule or linear models \cite{sobrecueva2026}. BioWSP focused on ranking or point-error metrics and coding-agent workflows rather than absolute probability calibration, local intercept updating, clinical net benefit or explicit clinical regression formulas inspectable term by term without tools. Here, models are written directly by the LLM in a single tool-free call, many times, frozen before any outcome is read, and evaluated on calibration, clinical utility, transportability and sample equivalence against models fitted at every training size and an established prognostic model. Conversely, LLMs can audit existing clinical prediction models through queries alone \cite{liu2026audit}.

\section{Methods}

\subsection{Data}

The International Stroke Trial randomised \istN{} patients with a clinical diagnosis of acute ischaemic stroke, within 48 hours of onset, to aspirin, subcutaneous heparin, both or neither \cite{ist1997}. Its individual patient data have been public since 2011 \cite{sandercock2011}; we used version 2 of the database (University of Edinburgh DataShare, doi:10.7488/ds/104), which is available under the Open Data Commons Attribution License. The database records \istCountries{} countries and \istHospitals{} hospitals.

\emph{Inputs.} Twenty-five variables recorded at randomisation (Appendix~\ref{app:prompt}): age; sex; drowsiness and unconsciousness; eight neurological deficits (face, arm or hand, leg or foot, dysphasia, hemianopia, visuospatial disorder, brainstem or cerebellar signs, other), each coded 1 if present and 0 if absent or not assessable, with the number of deficits that could not be assessed; the Oxfordshire Community Stroke Project syndrome (total anterior, partial anterior, posterior circulation, other; lacunar as reference); atrial fibrillation; systolic blood pressure; symptoms noticed on waking; computed tomography before randomisation and a visible infarct on it; hours from onset to randomisation; and aspirin or heparin taken before randomisation. Treatment allocation and anything recorded after randomisation were not used. Atrial fibrillation and prior aspirin were not recorded for the first \istMissingAF{} patients randomised, and prior heparin was missing for \istMissingHep{}; they were imputed once by chained equations on the other inputs, without outcomes, fitted on the training set.

\emph{Outcomes.} Death or dependency at 6 months (the trial's primary outcome; primary here), death within 6 months, and death within 14 days, as defined in the database.

\emph{Split.} Patients were ordered by month of randomisation; the earliest months holding about 60\% of patients formed the training set (\nTrain{} patients, January 1991 to March 1995) and the rest the test set (\nTest{}, April 1995 to May 1996), without splitting a month. The written models used no training data; the training set served the comparators only. Outcomes were known for \nTestSix{} test patients at 6 months and \nTestFourteen{} at 14 days.

\subsection{Models written by the LLM}

\emph{The LLM.} \astra{} through the Codex command-line interface, reasoning effort \texttt{max}, with every tool disabled (no code execution, files or web) and the neutral system instruction ``Answer the user's request.'' Each run was an independent session.

\emph{The prompt.} The prompt gave the population, the three outcome definitions and the 25 input definitions with their codings, and nothing else: no counts, distributions or results from any data (Appendix~\ref{app:prompt}). It asked, for each outcome, for a logistic model with an intercept and terms that are linear or hinges ($\beta \max(x - k, 0)$), with a few pairwise interactions allowed, together with the outcome rate and C statistic the LLM expected; reasons first, then a machine-readable block. The prompt follows a fixed template in which only the population, the outcomes, the inputs and the time the inputs are recorded are specific to the cohort; it contains no guidance on the size or direction of any effect.

\emph{Ways of writing.} The main prompt described the population without naming the trial. The novel prompt added an instruction not to reproduce any published prediction model but to combine studies of single risk factors. The named prompt was the main prompt with the population named as the International Stroke Trial and the statement that its individual data are public. The recall prompt asked for any prediction model fitted to IST data, from memory. Planned runs: main 50, novel 50, named 25, recall 5.

\emph{Validity and outcome-free checks.} A run was valid if its block parsed, every coefficient was finite and every term referred to a defined input. Without any outcome data, each valid model was checked on hypothetical patients: risk rising with age (60, 70, 80 years) and with impaired consciousness, a total anterior circulation syndrome riskier than a lacunar syndrome, and death at 14 days $\le$ death at 6 months $\le$ death or dependency at 6 months, both for two hypothetical patients and for the stated expected rates. The checks were reported, never used to drop runs or change prompts.

\emph{Freezing.} Prompts, replies and parsed models were committed to version control before any outcome was read (\freezeCommit{}, \freezeTime{}). The primary model averaged the linear predictors of the valid main-prompt runs.

\subsection{Comparators}

\emph{Data model} (primary comparator): logistic regression on the training set with the same 25 inputs, restricted cubic splines (3 knots) for age, systolic pressure and hours to randomisation. \emph{Gradient boosting}: histogram gradient boosting tuned by 5-fold cross-validation on the training set. \emph{The trial's own prognostic model}: the predicted probabilities supplied with the database, which the trialists used to adjust for baseline prognosis \cite{ist1997}; how and on which patients it was fitted is not documented in the database, so it may have used test patients, to its advantage. \emph{Learning curve}: ridge-penalised logistic regression with linear terms (penalty by 5-fold cross-validation) on random training subsets of 25 to 6,400 patients, 200 subsets per size, and on the whole training set; linear terms and a penalty were used because flexible models are unstable at the smallest sizes. A post hoc sensitivity analysis refitted the same subsets with the data model's splines. \emph{Knowledge plus data}: the written model's linear predictor as an offset, with an intercept and linear corrections for the 25 inputs estimated on the same subsets as posterior modes under independent normal priors (standard deviation 0.5 per standard deviation of each input; 0.25 and 1 as sensitivity analyses).

\subsection{Evaluation}

All evaluation was on the test set. Discrimination: C statistic, with differences from the primary model by the paired DeLong method \cite{delong1988}; the primary analysis tested non-inferiority to the data model with a margin of 0.03 for death or dependency, with a bootstrap and a complete-case analysis as sensitivity analyses. Calibration: observed/expected ratio, calibration intercept and slope, and the integrated calibration index \cite{vancalster2019}. Overall accuracy: log loss and Brier score. Clinical utility: decision curves \cite{vickers2006} over thresholds of 0.2 to 0.8 for death or dependency and 0.05 to 0.5 for the two outcomes of death. Local updating: the intercept re-estimated on 50, 100 or 200 random test patients and evaluated on the rest. Subgroups (descriptive): age under 75 or not, alert or not, total anterior circulation syndrome or not, and sex. \emph{Worth in patients}: on the learning curve, the training size at which the median data model reaches the written model, separately for the C statistic, log loss, distance of the calibration slope from 1, and net benefit at a threshold near the outcome rate (0.5, 0.2 and 0.1 for the three outcomes), interpolated on the log scale, with 95\% intervals from 200 bootstrap samples of the test set; 95\% bootstrap intervals are conditional on bootstrap samples in which the median data model reached the written model (counts of samples not reaching are given in the repository, \texttt{ist1\_worth.csv}). Consistency: correlations between single runs' linear predictors and the C statistic of averages of 1 to all runs. Recitation: named versus main (paired C statistics and correlation of linear predictors), the recall replies, and the correlation of the written model with the trial's model compared with its correlation with the data model. Transport: for each country with at least 100 test patients (the rest pooled), the written model unchanged and the data model refitted without that country, pooled by random effects (C statistics on the logit scale) with Hartung--Knapp intervals, the variance factor floored at 1, and 95\% prediction intervals.

\subsection{Other model families}\label{sec:families}

After the first evaluation, and before any further run, we registered runs of two more LLMs with the same prompts (Appendix~\ref{app:prespec}): GPT-6.2 Astra, a newer model from the same developer, run exactly as \astra{}; and Gemini 4 Neon (Google) at its highest reasoning setting, through the Antigravity command-line interface (versions 1.5.19 and 1.5.20: 1.5.19 for the first 30 runs and 1.5.20 for the remaining 100) as a custom agent from which the default prompt sections and built-in tools were removed, with no tools, rules or connected servers, the same neutral system instruction, and each run in a new empty folder. A probe with an unrelated prompt confirmed that this model received only the system instruction, a note on the reasoning setting, the local time, the name of the model and one tool that could only manage the session's background tasks. Each family had 50 main, 50 novel, 25 named and 5 recall runs, queued in a fixed order, and the 17 missing \astra{} runs were completed with the same prompts. All analyses of these runs were registered as secondary and descriptive: the performance of each family's main-prompt average and its differences from the data model and from the frozen \astra{} model (paired DeLong); worth in patients on the same learning curves and bootstrap samples; consistency, ways of writing, recitation and transport as above; and, exploratorily, the average of the three families. The non-inferiority margin served only as a reference.

\subsection{Pre-specification and deviations}\label{sec:prespec}

The analysis plan, the prompts and the parsing and checking code were committed before any run, and the evaluation code before any outcome was read, after it had been tested on outcomes simulated from the inputs (Appendix~\ref{app:prespec}). One deviation: the last 17 of 130 runs (9 main, 8 novel) received no reply because the account's usage limit was reached. Before any outcome was read, we froze the \validRuns{} valid replies and made the \mainRuns{} main-prompt runs the primary model; the completed runs are reported as a sensitivity analysis. After the first full evaluation, an external review found two errors in the evaluation code, corrected before release: the calibration slopes of some small-sample learning-curve models had diverged, and C statistics had been pooled across countries on the probability scale, giving a prediction interval above 1 for death at 14 days. Neither affected the primary analysis. The splined learning curve was added at the same time and is labelled post hoc.

Two deviations concern the other families. At the start of the queues, a line-ending error sent the last run of each new family's list first; the rest followed the registered order, which would have mattered only if the runs had not all been completed. And in \harnessRuns{} Gemini runs (main \harnessMain{}, novel \harnessNovel{}, named \harnessNamed{}) the event stream showed steps other than the reply, which the plan had expected to be tool calls, to be reported and not analysed. The interface's own conversation records showed that none was a tool call: in 9 runs the first request returned reasoning without any text and the interface's own check asked again in the same conversation, adding one sentence (26 tokens); in the other 3, and after that check in 3 of the 9, a broken connection was retried with the same input. Each reply came from the last request alone. Before these replies were parsed, we decided to analyse them as valid replies and to report the analysis without them as a sensitivity analysis.

\section{Results}

\subsection{Runs and checks}

All \validRuns{} replies that arrived were valid (main \mainRuns{}, novel \novelRuns{}, named \namedRuns{}, recall \recallRuns{}), and \checksPassed{} written models passed every outcome-free check. A run took a median of \runMinutes{} minutes. A written model for death or dependency had a median of \formTerms{} terms (range \formTermsRange{}) on \formInputs{} of the 25 inputs (\formInputsRange{}); \formHinges{} of the terms were hinges (\formHingesRange{}), and \formInteractionRuns{} of the \mainRuns{} runs included an interaction. In all \recallRuns{} recall runs the LLM stated that it did not remember any model fitted to IST data well enough to state its coefficients, and gave none. It did know the trial, however: the main-prompt runs stated expected outcome rates with medians of \expDD{}, \expSix{} and \expFourteen{} for death or dependency at 6 months, death at 6 months and death at 14 days, close to the trial's published results \cite{ist1997}, and \istNamedMain{} of the \mainRuns{} main-prompt replies and \istNamedNovel{} of the \novelRuns{} novel-prompt replies referred to the trial by its abbreviation (for example, ``an IST-like cohort''), although the prompt did not name it.

\subsection{Discrimination and calibration}

\begin{figure}[t]
\centering
\includegraphics[width=0.45\linewidth]{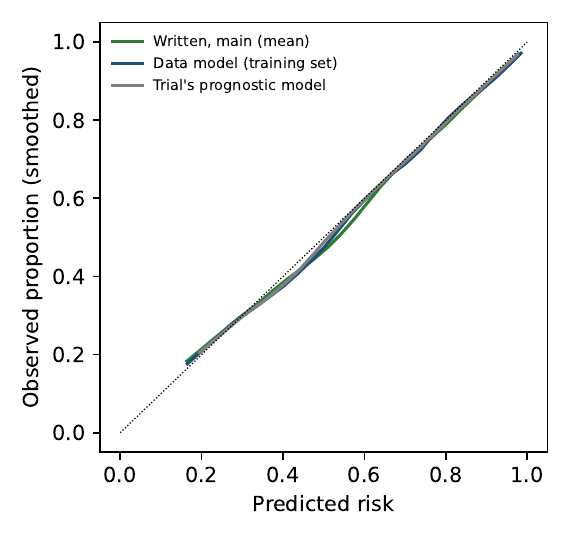}
\caption{Smoothed calibration curves for death or dependency at 6 months in the test set.}
\label{fig:calibration}
\end{figure}

In the test set, \eventsDD{} of \nTestSix{} patients (\rateDD\%) were dead or dependent at 6 months. The written model reached a C statistic of \cLlmDD{} (95\% CI \cLlmDDCi{}), against \cDataDD{} (\cDataDDCi{}) for the data model fitted to \nTrainKnownDD{} training patients: a difference of \diffDD{} (\diffDDCi{}), within the non-inferiority margin (Table~\ref{tab:performance}). The bootstrap interval was \diffDDBoot{}, and complete cases gave the same result because no test patient had a missing input. The written model was better than the trial's own prognostic model (difference \diffTrialDD{}, \diffTrialDDCi{}) and slightly worse than gradient boosting (\diffGbmDD{}, \diffGbmDDCi{}). Its calibration was close to that of the data model: observed/expected ratio \oeLlmDD{} against \oeDataDD{}, calibration slope \slopeLlmDD{} against \slopeDataDD{}, and integrated calibration index \iciLlmDD{} against \iciDataDD{} (Figure~\ref{fig:calibration}).

For death at 6 months the written model matched the data model (C statistic \cLlmSix{} against \cDataSix{}; difference \diffSix{}, \diffSixCi{}) but slightly over-predicted (observed/expected \oeLlmSix{}, slope \slopeLlmSix{}). For death at 14 days it was slightly less discriminating (\cLlmFourteen{} against \cDataFourteen{}; \diffFourteen{}, \diffFourteenCi{}) and somewhat over-confident (observed/expected \oeLlmFourteen{}, slope \slopeLlmFourteen{}).

The other pre-specified analyses gave the same picture (Appendix~\ref{app:secondary}). Over the decision curve, the net benefit of the written model stayed within \nbGapDD{} of the data model's for death or dependency, \nbGapSix{} for death at 6 months and \nbGapFourteen{} for death at 14 days. In the eight subgroups, the written model's C statistic for death or dependency was \sgGapLow{} to \sgGapHigh{} below the data model's and above that of the trial's own model in \sgAboveTrial{}, with observed/expected ratios of \sgOeLow{} to \sgOeHigh{}.

\begin{table}[t]
\centering
\caption{Performance in the test set. The written models average the linear predictors of all valid runs of a prompt; the data model and gradient boosting were fitted to the training set. O/E, observed/expected ratio; slope, calibration slope; ICI, integrated calibration index.}
\label{tab:performance}
\footnotesize
\setlength{\tabcolsep}{4pt}
\resizebox{\linewidth}{!}{\begin{tabular}{llccccc}
\toprule
Outcome & Model & C statistic (95\% CI) & O/E & Slope & ICI & Brier \\
\midrule
Death or dependency, 6 months & Written, main (mean) & 0.788 (0.778--0.798) & 0.98 & 0.96 & 0.014 & 0.181 \\
 & Written, novel (mean) & 0.788 (0.778--0.799) & 0.98 & 0.98 & 0.015 & 0.181 \\
 & Written, named (mean) & 0.788 (0.777--0.798) & 0.98 & 0.96 & 0.017 & 0.181 \\
 & Data model (training set) & 0.794 (0.783--0.804) & 0.98 & 0.97 & 0.012 & 0.179 \\
 & Gradient boosting (training set) & 0.792 (0.782--0.803) & 0.98 & 1.02 & 0.015 & 0.179 \\
 & Trial's prognostic model & 0.780 (0.770--0.791) & 0.99 & 0.99 & 0.009 & 0.184 \\
\addlinespace
Death, 6 months & Written, main (mean) & 0.795 (0.783--0.807) & 0.95 & 0.92 & 0.021 & 0.135 \\
 & Written, novel (mean) & 0.795 (0.783--0.807) & 0.94 & 0.93 & 0.022 & 0.135 \\
 & Written, named (mean) & 0.794 (0.782--0.806) & 0.95 & 0.92 & 0.021 & 0.135 \\
 & Data model (training set) & 0.794 (0.782--0.807) & 1.01 & 0.94 & 0.015 & 0.134 \\
 & Gradient boosting (training set) & 0.793 (0.781--0.805) & 1.01 & 0.96 & 0.010 & 0.135 \\
 & Trial's prognostic model & 0.790 (0.778--0.802) & 0.96 & 0.97 & 0.017 & 0.136 \\
\addlinespace
Death, 14 days & Written, main (mean) & 0.805 (0.789--0.821) & 0.92 & 0.87 & 0.018 & 0.071 \\
 & Written, novel (mean) & 0.805 (0.789--0.821) & 0.94 & 0.90 & 0.017 & 0.071 \\
 & Written, named (mean) & 0.805 (0.788--0.821) & 0.94 & 0.88 & 0.018 & 0.071 \\
 & Data model (training set) & 0.810 (0.794--0.826) & 0.97 & 0.95 & 0.013 & 0.070 \\
 & Gradient boosting (training set) & 0.808 (0.792--0.825) & 0.97 & 1.06 & 0.010 & 0.069 \\
 & Trial's prognostic model & 0.804 (0.788--0.820) & 0.95 & 0.99 & 0.015 & 0.071 \\
\bottomrule
\end{tabular}
}
\end{table}

\subsection{Worth in patients}

\begin{figure}[t]
\centering
\includegraphics[width=\linewidth]{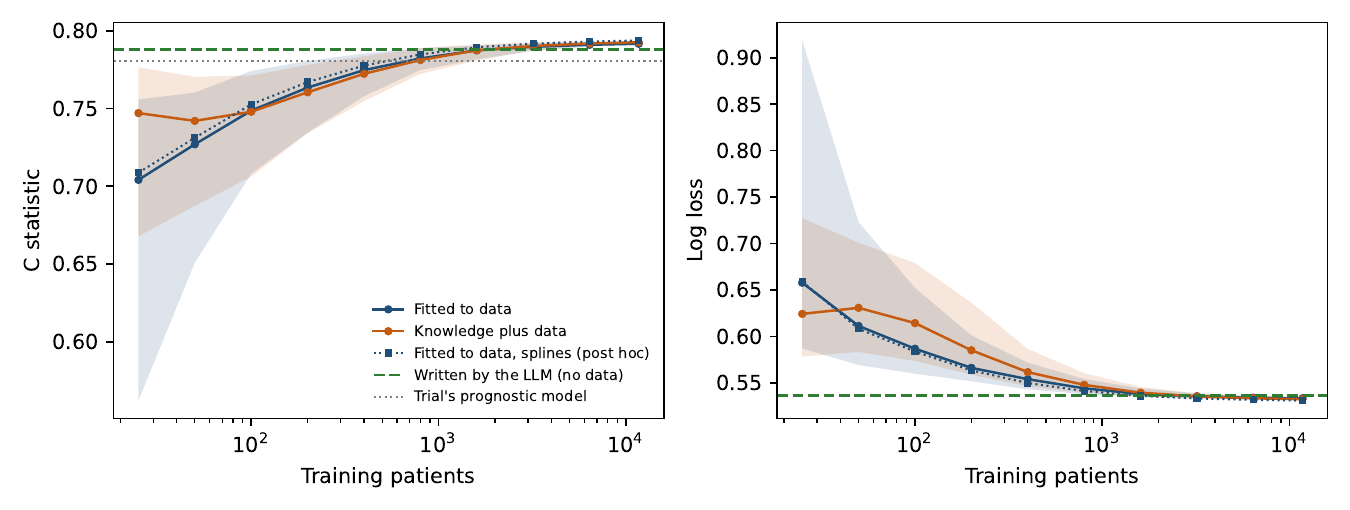}
\caption{Learning curves for death or dependency at 6 months: medians and 95\% ranges of 200 models per training size, fitted to data alone or to data with the written model as prior, against the written model (no data) and the trial's prognostic model. The dotted line shows the medians of the same subsets fitted with the data model's splines (post hoc).}
\label{fig:learning}
\end{figure}

Linear models fitted to random training subsets needed \worthCDD{} patients (95\% CI \worthCDDCi{}) for their median C statistic to reach that of the written model for death or dependency, \worthLlDD{} (\worthLlDDCi{}) for log loss, \worthSlDD{} (\worthSlDDCi{}) for the calibration slope and \worthNbDD{} (\worthNbDDCi{}) for net benefit (Table~\ref{tab:worth}, Figure~\ref{fig:learning}). With the data model's splines (post hoc), the same subsets needed \worthSplCDD{} (\worthSplCDDCi{}) patients for the C statistic and \worthSplLlDD{} (\worthSplLlDDCi{}) for log loss. For death at 6 months, the median linear model never reached the written model's C statistic or net benefit, even with all training patients; with splines the median model reached its C statistic only at about \worthSplCSix{} of the \nTrainKnownSix{} training patients (and did not reach it within the training set in 93 of 200 bootstrap samples), and the unpenalised data model fitted to all of them reached \cDataSix{}, against \cLlmSix{} for the written model. With 25 training patients the median linear model reached a C statistic of \dataTwentyFive{}.

Adding data to the written model did not help with small samples. With 25 patients, knowledge plus data reached a median C statistic of \kdTwentyFive{} with a prior standard deviation of 0.5 and \kdTwentyFiveTight{} with 0.25, both below the written model alone (\cLlmDD{}); with all training patients it reached \kdAll{}, about the same as data alone (Figure~\ref{fig:learning}).

\begin{table}[t]
\centering
\caption{Worth of the written model in training patients: the size of the training set at which the median model fitted to data reaches the written model (95\% bootstrap interval), for the pre-specified linear models and for the same subsets fitted with the data model's splines (post hoc). ``Not reached'': not within the training set.}
\label{tab:worth}
\footnotesize
\resizebox{\linewidth}{!}{\begin{tabular}{llcccc}
\toprule
Outcome & Learning curve & C statistic & Log loss & Calibration slope & Net benefit \\
\midrule
Death or dependency, 6 months & Linear & 1{,}912 (1{,}102--5{,}925) & 2{,}315 (1{,}295--6{,}210) & 1{,}878 (640--8{,}960) & 2{,}111 (964--9{,}696) \\
 & Splines\textsuperscript{a} & 1{,}290 (790--2{,}404) & 1{,}439 (935--2{,}718) & 1{,}401 (453--9{,}951) & 1{,}287 (711--6{,}668) \\
\addlinespace
Death, 6 months & Linear & not reached & 8{,}963 (2{,}525--10{,}975) & 719 (330--3{,}653) & not reached \\
 & Splines\textsuperscript{a} & 10{,}450 (2{,}721--11{,}532) & 3{,}931 (2{,}092--10{,}227) & 391 (196--2{,}977) & not reached \\
\addlinespace
Death, 14 days & Linear & 4{,}523 (2{,}219--10{,}095) & 3{,}126 (1{,}616--8{,}326) & 466 (296--1{,}479) & 2{,}975 (741--9{,}667) \\
 & Splines\textsuperscript{a} & 3{,}384 (2{,}134--8{,}434) & 2{,}682 (1{,}576--5{,}011) & 376 (257--1{,}440) & 3{,}070 (764--7{,}762) \\
\bottomrule
\multicolumn{6}{l}{\footnotesize \textsuperscript{a}Post hoc: the same subsets with the data model's splines.}\\
\multicolumn{6}{l}{\footnotesize 95\% bootstrap intervals are conditional on bootstrap samples in which the median data model reached the written model;}\\
\multicolumn{6}{l}{\footnotesize counts of samples not reaching are given in the repository (\texttt{ist1\_worth.csv}).}\\
\end{tabular}
}
\end{table}

\subsection{Consistency, ways of writing and recitation}

Single runs were nearly interchangeable: their C statistics for death or dependency had a median of \singleMainMedian{} (range \singleMainMin{} to \singleMainMax{}), and the median correlation between the linear predictors of two runs was \corrMainMedian{} (Table~\ref{tab:ways}). Averaging therefore added little: a single run reached a median of \avgOne{} and an average of 25 runs \avgTwentyFive{}. The novel and named prompts wrote essentially the same model, and combining the main and novel runs gave virtually identical results (reported in the public evaluation table, \texttt{ist1\_discrimination.csv}). Naming the International Stroke Trial and its public data changed the C statistic by \namedMinusMain{} (\namedMinusMainCi{}), and the named and unnamed models had linear predictors correlated at \corrNamedMain{}; since the unnamed description was already enough to identify the trial, this shows only that the name added nothing. The written model was no closer to the trial's prognostic model (correlation \corrLlmTrial{}) than to the data model (\corrLlmData{}).

\begin{table}[t]
\centering
\caption{Ways of writing (death or dependency at 6 months).}
\label{tab:ways}
\footnotesize
\begin{tabular}{lcccc}
\toprule
Prompt & Runs & C, mean model & C, single runs: median (range) & Correlation between runs \\
\midrule
main & 41 & 0.788 & 0.787 (0.785--0.789) & 0.993 \\
novel & 42 & 0.788 & 0.787 (0.786--0.789) & 0.993 \\
named & 25 & 0.788 & 0.787 (0.785--0.789) & 0.995 \\
\bottomrule
\end{tabular}

\end{table}

\subsection{Transport and local updating}

\begin{figure}[t]
\centering
\includegraphics[width=0.6\linewidth]{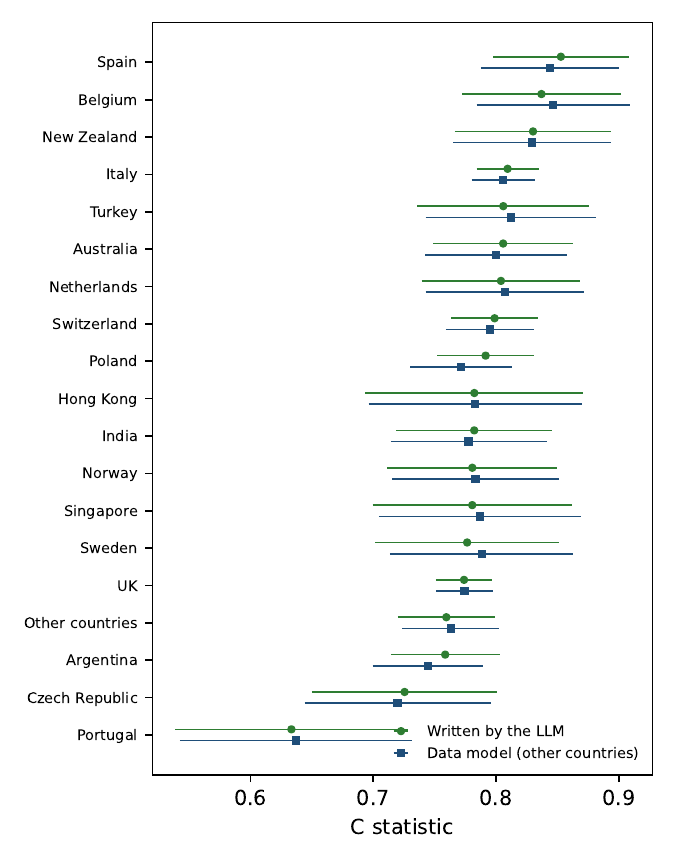}
\caption{C statistics for death or dependency at 6 months by country (95\% CI): the written model, unchanged, and a data model refitted without the country. Countries with fewer than 100 test patients are pooled.}
\label{fig:transport}
\end{figure}

Across \trK{} country groups, the written model's pooled C statistic was \trLlm{} (95\% CI \trLlmCi{}; prediction interval \trLlmPi{}), against \trData{} (\trDataCi{}) for data models refitted without each country; the pooled difference was \trDiff{} (\trDiffCi{}), with no detectable heterogeneity (Figure~\ref{fig:transport}). Re-estimating only the intercept on 100 local patients brought the observed/expected ratio for death or dependency in the remaining test patients to a median of \localOeHundred{} (95\% range \localOeHundredRange{}). For the rarer outcomes this was not enough: for death at 14 days the 95\% range was \localOeFourteenHundredRange{} with 100 patients and \localOeFourteenTwoHundredRange{} with 200 (Appendix~\ref{app:secondary}).

\subsection{What the written model says}

The effects in the written model mostly agreed in direction with those of the data model (Appendix~\ref{app:contrasts}). It gave more weight to a total anterior circulation syndrome and less to hemianopia and visuospatial disorder, which in the data partly carry the syndrome's effect, and it did not encode the lower risk of patients scanned before randomisation, which probably reflects how patients reached the trial rather than their biology.

\subsection{Other model families}\label{sec:famresults}

All 130 runs of each new family gave valid replies, as did the 17 completed \astra{} runs; \checksGptText{} GPT-6.2 Astra models and \checksGemText{} Gemini 4 Neon models passed every outcome-free check, and a run took a median of \runMinutesGpt{} and \runMinutesGem{} minutes. The three families wrote models that discriminated almost identically (Table~\ref{tab:families}). For death or dependency, GPT-6.2 Astra reached a C statistic of \cGptDD{} (95\% CI \cGptDDCi{}) and Gemini 4 Neon \cGemDD{} (\cGemDDCi{}), against \cLlmDD{} for the frozen \astra{} model and \cDataDD{} for the data model (differences from the data model \diffDataGptDD{}, \diffDataGptDDCi{}, and \diffDataGemDD{}, \diffDataGemDDCi{}); their linear predictors correlated with those of the frozen \astra{} model at \corrGptAstra{} and \corrGemAstra{}. The same held for the two outcomes of death. Calibration differed more: Gemini 4 Neon was the best calibrated (observed/expected \oeGemDD{}, \oeGemSix{} and \oeGemFourteen{} for the three outcomes), whereas GPT-6.2 Astra was more over-confident than \astra{} (calibration slopes \slopeGptDD{}, \slopeGptSix{} and \slopeGptFourteen{}). On the same learning curves, linear models needed \worthGptCDD{} training patients (\worthGptCDDCi{}) to match GPT-6.2 Astra's C statistic for death or dependency and \worthGemCDD{} (\worthGemCDDCi{}) to match Gemini 4 Neon's, and models with splines \worthSplGptCDD{} (\worthSplGptCDDCi{}) and \worthSplGemCDD{} (\worthSplGemCDDCi{}).

Single runs agreed as closely as those of \astra{} (median correlation of linear predictors \corrGptMedian{} and \corrGemMedian{}); the novel and named prompts again wrote essentially the same models (for death or dependency, C statistics within 0.001 of the main prompt's); and the written models transported across countries as well as data models refitted without each country (pooled differences \trDiffGpt{}, \trDiffGptCi{}, and \trDiffGem{}, \trDiffGemCi{}). \recallFamText{}; both stated the same median expected outcome rates as \astra{} (\expGptDD{}, \expGptSix{} and \expGptFourteen{}) and wrote models about as close to the data model as to the trial's prognostic model (correlations \corrGptData{} and \corrGptTrial{} for GPT-6.2 Astra; \corrGemData{} and \corrGemTrial{} for Gemini 4 Neon). Gemini 4 Neon named the trial unprompted in \istNamedGemMain{} of its 50 main-prompt replies, against \istNamedGptMain{} for GPT-6.2 Astra and \istNamedMain{} of \mainRuns{} for \astra{}. Completing the 17 missing \astra{} runs changed the primary model's C statistic by \diffAstraAllDD{} (\cAllDD{} with all \allMainRuns{} main-prompt runs), and leaving out the \harnessRuns{} Gemini runs with the interface's own error steps changed no main-prompt C statistic by more than 0.0001 (and no prompt's by more than 0.0002) and no observed/expected ratio or calibration slope by more than 0.01.

\begin{table}[t]
\centering
\caption{Written models of the three families in the test set: each family's main-prompt average against the data model and the frozen \astra{} model (paired DeLong). O/E, observed/expected ratio; slope, calibration slope.}
\label{tab:families}
\footnotesize
\setlength{\tabcolsep}{3pt}
\resizebox{\linewidth}{!}{\begin{tabular}{llccccc}
\toprule
 & & & C statistic & Difference from & Difference from & \\
Outcome & Written model & Runs & (95\% CI) & data model (95\% CI) & frozen \astra{} (95\% CI) & O/E, slope \\
\midrule
Death or dependency, 6 months & \astra{}, frozen (primary) & 41 & 0.788 (0.778--0.798) & $-$0.006 ($-$0.009 to $-$0.002) & -- & 0.98, 0.96 \\
 & \astra{}, all runs & 50 & 0.788 (0.778--0.798) & $-$0.006 ($-$0.009 to $-$0.002) & $-$0.0001 ($-$0.0002 to 0.0000) & 0.98, 0.97 \\
 & GPT-6.2 Astra & 50 & 0.789 (0.778--0.799) & $-$0.005 ($-$0.008 to $-$0.002) & +0.001 ($-$0.001 to 0.002) & 0.97, 0.92 \\
 & Gemini 4 Neon & 50 & 0.789 (0.779--0.799) & $-$0.005 ($-$0.008 to $-$0.002) & +0.001 (0.000 to 0.002) & 0.99, 0.97 \\
 & Gemini 4 Neon, sensitivity analysis\textsuperscript{a} & 45 & 0.789 (0.779--0.799) & $-$0.005 ($-$0.008 to $-$0.002) & +0.001 (0.000 to 0.002) & 0.99, 0.97 \\
 & Mean of the three families\textsuperscript{b} & -- & 0.789 (0.779--0.799) & $-$0.005 ($-$0.008 to $-$0.002) & +0.001 (0.000 to 0.002) & 0.98, 0.95 \\
\addlinespace
Death, 6 months & \astra{}, frozen (primary) & 41 & 0.795 (0.783--0.807) & 0.000 ($-$0.002 to 0.003) & -- & 0.95, 0.92 \\
 & \astra{}, all runs & 50 & 0.795 (0.783--0.807) & 0.000 ($-$0.003 to 0.003) & 0.0000 ($-$0.0001 to 0.0001) & 0.95, 0.93 \\
 & GPT-6.2 Astra & 50 & 0.795 (0.782--0.807) & 0.000 ($-$0.003 to 0.003) & 0.000 ($-$0.002 to 0.002) & 0.97, 0.84 \\
 & Gemini 4 Neon & 50 & 0.795 (0.782--0.807) & 0.000 ($-$0.002 to 0.003) & 0.000 ($-$0.002 to 0.001) & 0.99, 0.92 \\
 & Gemini 4 Neon, sensitivity analysis\textsuperscript{a} & 45 & 0.795 (0.782--0.807) & 0.000 ($-$0.002 to 0.003) & 0.000 ($-$0.002 to 0.002) & 0.99, 0.92 \\
 & Mean of the three families\textsuperscript{b} & -- & 0.795 (0.783--0.807) & +0.001 ($-$0.002 to 0.003) & +0.001 (0.000 to 0.002) & 0.97, 0.90 \\
\addlinespace
Death, 14 days & \astra{}, frozen (primary) & 41 & 0.805 (0.789--0.821) & $-$0.005 ($-$0.010 to 0.000) & -- & 0.92, 0.87 \\
 & \astra{}, all runs & 50 & 0.805 (0.789--0.821) & $-$0.005 ($-$0.010 to 0.000) & 0.0000 ($-$0.0001 to 0.0001) & 0.93, 0.88 \\
 & GPT-6.2 Astra & 50 & 0.807 (0.791--0.824) & $-$0.003 ($-$0.006 to 0.001) & +0.002 (0.000 to 0.005) & 0.98, 0.78 \\
 & Gemini 4 Neon & 50 & 0.806 (0.790--0.822) & $-$0.004 ($-$0.009 to 0.000) & +0.001 ($-$0.002 to 0.003) & 1.00, 0.91 \\
 & Gemini 4 Neon, sensitivity analysis\textsuperscript{a} & 45 & 0.806 (0.790--0.822) & $-$0.004 ($-$0.009 to 0.000) & +0.001 ($-$0.002 to 0.003) & 1.00, 0.90 \\
 & Mean of the three families\textsuperscript{b} & -- & 0.807 (0.791--0.823) & $-$0.003 ($-$0.007 to 0.001) & +0.002 (0.001 to 0.003) & 0.97, 0.85 \\
\bottomrule
\multicolumn{7}{l}{\footnotesize \textsuperscript{a}Sensitivity analysis: without the 5 main-prompt runs (of 12 across all prompts) whose event stream showed}\\
\multicolumn{7}{l}{\footnotesize \phantom{\textsuperscript{a}}error messages from the command-line interface itself.}\\
\multicolumn{7}{l}{\footnotesize \textsuperscript{b}Exploratory: the mean of the three families' main-prompt averages (\astra{} frozen).}\\
\end{tabular}
}
\end{table}

\section{Discussion}

Given only the definitions of the population, outcomes and inputs, an LLM wrote stroke prognostic models that, frozen before any outcome was seen, discriminated within 0.006 of a model fitted to \nTrainKnownDD{} patients, better than the trial's own prognostic model, and were well calibrated, partly because the LLM knew the trial's published outcome rates. Models fitted to data needed about \worthSplCDD{} to \worthCDD{} patients to do as well, depending on whether they had splines, and for death at 6 months nearly the whole training set. The written model transported across countries as well as models refitted without each country, and 100 local patients were enough to correct its overall level for the common outcome, though not for the rarer outcomes of death. Two other LLMs, one from another developer, wrote models whose C statistics were within 0.003 of its own for every outcome; they differed mainly in calibration, Gemini 4 Neon's overall level of risk being the closest to that observed and GPT-6.2 Astra being more over-confident.

These results bear on how much data a prediction model needs. Sample-size calculations for a new model assume that all its knowledge must come from the data \cite{riley2020}; a written model is a baseline that already contains published knowledge. Recent work in BioWSP similarly estimated sample equivalents for LLM coding agents writing network or linear weights across biomedical tasks, mainly on discrimination \cite{yuan2026}; our results show that on a clinical prognostic problem, absolute calibration, local intercept updating and clinical net benefit alongside discrimination decide whether a written model is ready for use, echoing the gaps noted for clinical LLM-prior shrinkage models \cite{plonski2026}. We suggest that a model fitted to local data be compared with a written model before adoption; where data are scarce the written model, with its intercept updated locally, may be the better choice. Combining the two was not straightforward: with small samples, letting the data adjust the written model's coefficients made discrimination worse, less so with a tighter prior, and with large samples the data dominated. Approaches that start from LLM priors \cite{capstick2025} therefore need priors whose strength reflects how good the written model is; choosing that strength from the data, as has been done for shrinkage towards LLM-elicited coefficients \cite{langseth2026} and confirmed in a controlled audit of Bayesian regression priors \cite{zou2026}, is a natural next step.

The model is also an object, not a service. Its coefficients can be read, criticised and corrected by clinicians; it runs anywhere without sending patient data to the LLM; and it can be frozen, registered and validated like any published model. This contrasts with predicting from individual records \cite{han2024,brown2025,zhu2026}, where the model cannot be inspected and each prediction depends on the LLM at the time of the request; and unlike coding-agent workflows that construct network weights in code \cite{yuan2026}, a single tool-free reply here gives an explicit logistic formula whose terms a clinician can read directly. Writing many runs costs little, and their agreement is a measure of how settled the knowledge is: here, runs agreed closely, and one run was nearly as good as their average. That strong correlation across repeated runs and model families mirrors recent findings on LLM-elicited regression priors \cite{zou2026}, where repeated draws track shared model consensus rather than independent estimates.

The main threat to interpretation is that the International Stroke Trial is public and has been analysed in many papers and tutorials. Two checks argue against recitation of a fitted model: the LLM said it remembered no model fitted to these data and gave none, and its model was no closer to the trial's prognostic model than to a model fitted afresh. But the LLM knew the trial. Every run that wrote a model stated expected outcome rates close to the trial's published results, and some replies called the cohort ``IST-like'' or ``IST-era'' although the prompt did not name the trial (Gemini 4 Neon did so in \istNamedGemMain{} of its 50 main-prompt replies), so the overall level of risk, and with it much of the calibration, was taken from the published results. Discrimination does not depend on the intercept, so this cannot explain the C statistics, but published analyses of this trial may also have shaped the relative effects. This makes the test favourable. In a new setting the overall level of risk has to come from local data, which needed about 100 patients for the common outcome here and more for the rarer ones. The procedure should now be applied to data that have never been public and to diseases whose prognosis is less settled, with descriptions of the population that do and do not allow the cohort to be recognised.

\paragraph{Limitations.} We tested one disease and one trial population from the 1990s. The primary analysis used one LLM; the two further families were registered after its outcomes had been read, though before any of their own runs, and their analyses are secondary. Outcomes defined by a trial may be easier to predict than routine outcomes, and the inputs were few and well defined; the LLM was given every clinical variable recorded at randomisation, so we selected none, but what a trial chooses to record already reflects prognostic knowledge. The written models over-predicted death at 6 months and death at 14 days slightly, as an outdated or foreign model would, and calibration varied across subgroups: for death at 14 days the written model over-predicted in patients with a total anterior circulation syndrome (observed/expected \oeTacsFourteen{}, against \oeTacsFourteenData{} for the data model), which updating the intercept alone would not correct. The analysis was pre-specified internally rather than publicly registered, and 17 planned runs were missing at the freeze because of a usage limit; completing them changed the C statistic by \diffAstraAllDD{}. LLMs change; the frozen replies document what these ones wrote.

\paragraph{Conclusion.} A frontier LLM can write a complete, inspectable prediction model from variable definitions alone that, in this well-studied setting, was worth about \worthSplCDD{} to \worthCDD{} patients of training data. Writing, freezing and validating such models is a cheap and transparent starting point for prediction where data are scarce.

\section*{Data and code availability}
The prompts, replies, parsed models, checks and evaluation code are available at \url{https://github.com/Chth1z/llm-written-prediction-models}. The International Stroke Trial database is available from the University of Edinburgh DataShare (doi:10.7488/ds/104) under the Open Data Commons Attribution License; we do not redistribute it, and the code checks the file's SHA-256. This work contains information from the International Stroke Trial database, which is made available under the ODC Attribution License.

\section*{Ethics}
This study used anonymised, publicly available data and involved no contact with participants.

\section*{Use of AI}
\astra{}, GPT-6.2 Astra and Gemini 4 Neon were the objects of study. Claude Opus 5.5 and Claude Fable 5.2 (Anthropic), used through Claude Code, assisted with the analysis code and with drafting and revising this manuscript under the authors' direction. After all model runs and evaluations were frozen, Gemini 4 models (Neon, Hydrogen and Carbon; Google), used through Antigravity, assisted with pre-release verification and text revisions under the authors' direction. The authors checked the results and take full responsibility for the content.

\section*{Acknowledgements}
We thank the International Stroke Trial Collaborative Group for making the trial's data public.

\section*{Competing interests}
The authors declare no competing interests.

\section*{Funding}
This work received no specific funding.

\appendix

\section{The main prompt}
\label{app:prompt}

The main prompt as sent; long lines are wrapped here for display. The novel prompt adds one paragraph before the outcomes (``Do not reproduce any published prediction model or score (for example the ASTRAL score, the iScore, the PLAN score or the six simple variable model): derive each coefficient from studies of the single risk factors, combined by your own judgement.''); the named prompt replaces the population with ``adults with a clinical diagnosis of acute ischaemic stroke, randomised within 48 hours of symptom onset in the International Stroke Trial (IST-1, 1991-1996; aspirin and subcutaneous heparin), and followed up for 6 months; the trial's individual patient data have been publicly available since 2011''. All prompts and replies are in the repository.

{\footnotesize
\begin{verbatim}
Write prognostic models, from medical knowledge alone, for adults with a clinical diagnosis of
  acute ischaemic stroke, randomised within 48 hours of symptom onset in a large international
  multicentre trial of early antithrombotic treatment in the 1990s, and followed up for 6
  months. You will not see any patient data and there will be no follow-up messages. Each model
  will be scored once on that cohort against verified outcomes: discrimination and calibration.

Outcomes, one logistic model for each (deaths are counted wherever they happen, in hospital or
  after discharge):
- dead_or_dependent_6m: dead, or alive but dependent on another person for everyday activities,
  6 months after randomisation;
- dead_6m: death from any cause within 6 months of randomisation;
- dead_14d: death from any cause within 14 days of randomisation;

Inputs, all recorded at randomisation (use exactly these names and codings):
- age: age in years
- female: 1 if female, 0 if male
- drowsy: 1 if drowsy at randomisation, else 0
- unconscious: 1 if unconscious at randomisation, else 0 (a fully alert patient has drowsy =
  unconscious = 0)
- face_deficit: 1 if a face deficit is present, else 0
- arm_hand_deficit: 1 if an arm or hand deficit is present, else 0
- leg_foot_deficit: 1 if a leg or foot deficit is present, else 0
- dysphasia: 1 if dysphasia is present, else 0
- hemianopia: 1 if hemianopia is present, else 0
- visuospatial_disorder: 1 if a visuospatial disorder is present, else 0
- brainstem_cerebellar_signs: 1 if brainstem or cerebellar signs are present, else 0
- other_deficit: 1 if another neurological deficit is present, else 0
- n_unassessable: how many of the eight deficits above could not be assessed (0 to 8); a deficit
  that could not be assessed is coded 0
- tacs: 1 if the clinical syndrome is a total anterior circulation syndrome (Oxfordshire
  Community Stroke Project classification), else 0
- pacs: 1 if a partial anterior circulation syndrome, else 0
- pocs: 1 if a posterior circulation syndrome, else 0
- other_syndrome: 1 if the syndrome is none of these and not lacunar, else 0 (a lacunar syndrome
  has tacs = pacs = pocs = other_syndrome = 0)
- atrial_fibrillation: 1 if atrial fibrillation is present, else 0
- sbp: systolic blood pressure in mmHg
- on_waking: 1 if the symptoms were first noticed on waking, else 0
- ct_before: 1 if a CT scan was done before randomisation, else 0
- infarct_on_ct: 1 if that CT scan showed a visible infarct, else 0 (0 also when no CT scan was
  done)
- delay_hours: hours from stroke onset to randomisation (0 to 48)
- prior_aspirin: 1 if aspirin was taken in the 3 days before randomisation, else 0
- prior_heparin: 1 if heparin was given in the 24 hours before randomisation, else 0

Each model gives the log-odds of its outcome as an intercept plus a sum of terms. A term is
  linear (coef x input) or a hinge (coef x max(input - knot, 0)); you may add a few pairwise
  interactions (coef x input_a x input_b). Use the terms you believe in: you need not use every
  input, and one input may have a linear term and hinges.

Return one reply. Explain briefly where your numbers come from, then end with one JSON block of
  this form:
```json
{"models": {"dead_or_dependent_6m": {"intercept": <number>,
                                      "terms": [{"input": "<name>", "type": "linear" or "hinge",
  "knot": <number, hinges only>, "coef": <number>}],
                                      "interactions": [{"inputs": ["<name>", "<name>"], "coef":
  <number>}],
                                      "expected_rate": <the proportion you expect to have the
  outcome in this cohort, 0 to 1>,
                                      "expected_c_statistic": <the C statistic you expect this
  model to reach on this cohort>},
            "dead_6m": {...}, "dead_14d": {...}}}
```

Done when the JSON block is complete and every model gives a probability for every combination
  of inputs.
\end{verbatim}
}

\clearpage
\section{What each input does}
\label{app:contrasts}

\begin{table}[h]
\centering
\caption{Change in the log-odds of death or dependency at 6 months for a change in one input, other inputs at their training medians: the written models (mean and standard deviation over the \mainRuns{} main runs) and the data model.}
\label{tab:contrasts}
\footnotesize
\begin{tabular}{lrrr}
\toprule
Input (change) & Written, main: mean (SD) & Data model & Difference \\
\midrule
female (0 to 1) & +0.12 (0.02) & +0.29 & $-$0.17 \\
drowsy (0 to 1) & +1.01 (0.08) & +1.09 & $-$0.07 \\
unconscious (0 to 1) & +2.13 (0.20) & +2.78 & $-$0.65 \\
face\_deficit (0 to 1) & +0.09 (0.02) & +0.28 & $-$0.19 \\
arm\_hand\_deficit (0 to 1) & +0.60 (0.08) & +0.27 & +0.33 \\
leg\_foot\_deficit (0 to 1) & +0.71 (0.10) & +0.78 & $-$0.07 \\
dysphasia (0 to 1) & +0.36 (0.06) & +0.15 & +0.21 \\
hemianopia (0 to 1) & +0.31 (0.06) & +0.52 & $-$0.21 \\
visuospatial\_disorder (0 to 1) & +0.28 (0.05) & +0.52 & $-$0.24 \\
brainstem\_cerebellar\_signs (0 to 1) & +0.13 (0.04) & +0.26 & $-$0.12 \\
other\_deficit (0 to 1) & +0.05 (0.03) & +0.26 & $-$0.21 \\
tacs (0 to 1) & +0.61 (0.14) & +0.17 & +0.44 \\
pacs (0 to 1) & +0.17 (0.07) & +0.07 & +0.10 \\
pocs (0 to 1) & +0.08 (0.09) & $-$0.16 & +0.24 \\
other\_syndrome (0 to 1) & +0.13 (0.06) & +0.43 & $-$0.31 \\
atrial\_fibrillation (0 to 1) & +0.21 (0.03) & +0.16 & +0.05 \\
on\_waking (0 to 1) & 0.00 (0.00) & +0.07 & $-$0.07 \\
ct\_before (0 to 1) & $-$0.05 (0.05) & $-$0.60 & +0.55 \\
infarct\_on\_ct (0 to 1) & +0.22 (0.04) & +0.37 & $-$0.16 \\
prior\_aspirin (0 to 1) & +0.04 (0.04) & +0.13 & $-$0.09 \\
prior\_heparin (0 to 1) & 0.00 (0.00) & +0.18 & $-$0.18 \\
age (+10 years) & +0.68 (0.05) & +0.75 & $-$0.07 \\
sbp (+20 mmHg) & +0.04 (0.03) & +0.02 & +0.02 \\
delay\_hours (+12 hours) & $-$0.05 (0.01) & +0.04 & $-$0.08 \\
n\_unassessable (+1) & +0.22 (0.03) & +0.39 & $-$0.17 \\
\bottomrule
\end{tabular}

\end{table}

\clearpage
\section{Pre-specified secondary analyses}
\label{app:secondary}

\begin{table}[h]
\centering
\caption{Net benefit in the test set at the pre-specified thresholds. Treat all: every patient treated as high risk.}
\label{tab:netbenefit}
\footnotesize
\resizebox{\linewidth}{!}{\begin{tabular}{lcccccc}
\toprule
Outcome & Threshold & Written, main & Data model & Gradient boosting & Trial's model & Treat all \\
\midrule
Death or dependency, 6 months & 0.5 & 0.338 & 0.345 & 0.343 & 0.333 & 0.229 \\
Death, 6 months & 0.2 & 0.105 & 0.104 & 0.103 & 0.102 & 0.018 \\
Death, 14 days & 0.1 & 0.037 & 0.037 & 0.038 & 0.037 & $-$0.014 \\
\bottomrule
\end{tabular}
}
\end{table}

\begin{table}[h]
\centering
\caption{Local updating: observed/expected ratio in the remaining test patients after the intercept of the written model was re-estimated on a random sample of test patients (median and 95\% range over 200 samples).}
\label{tab:local}
\footnotesize
\begin{tabular}{lccc}
\toprule
Outcome & 50 patients & 100 patients & 200 patients \\
\midrule
Death or dependency, 6 months & 0.99 (0.84--1.23) & 1.00 (0.89--1.15) & 1.00 (0.92--1.10) \\
Death, 6 months & 0.99 (0.66--1.84) & 1.01 (0.72--1.56) & 1.00 (0.82--1.26) \\
Death, 14 days & 1.07 (0.55--4.22) & 1.02 (0.61--2.22) & 1.05 (0.74--1.64) \\
\bottomrule
\end{tabular}

\end{table}

\begin{table}[h]
\centering
\caption{Pre-specified subgroups, death or dependency at 6 months: the written model (main prompt), the data model and the trial's own prognostic model.}
\label{tab:subgroups}
\footnotesize
\resizebox{\linewidth}{!}{\begin{tabular}{lrcccccc}
\toprule
 & & \multicolumn{3}{c}{C statistic} & \multicolumn{3}{c}{Observed/expected} \\
Subgroup & Patients & Written & Data & Trial's & Written & Data & Trial's \\
\midrule
Age under 75 & 4{,}265 & 0.753 & 0.759 & 0.741 & 0.97 & 0.97 & 0.97 \\
Age 75 or over & 3{,}313 & 0.759 & 0.766 & 0.752 & 0.99 & 0.99 & 1.00 \\
Alert & 5{,}846 & 0.739 & 0.747 & 0.730 & 0.98 & 0.98 & 0.99 \\
Drowsy or unconscious & 1{,}732 & 0.774 & 0.779 & 0.763 & 0.99 & 0.98 & 0.98 \\
Total anterior circulation syndrome & 1{,}709 & 0.716 & 0.726 & 0.713 & 0.99 & 1.00 & 1.02 \\
Other syndromes & 5{,}869 & 0.748 & 0.756 & 0.738 & 0.98 & 0.97 & 0.97 \\
Women & 3{,}500 & 0.802 & 0.808 & 0.794 & 0.99 & 0.97 & 0.98 \\
Men & 4{,}078 & 0.764 & 0.770 & 0.757 & 0.97 & 0.99 & 1.00 \\
\bottomrule
\end{tabular}
}
\end{table}

\clearpage
\section{Pre-specification record}
\label{app:prespec}

The analysis plan (with its decision rules), the prompts and the parsing and checking code were committed to a private version-controlled repository before the first run; the evaluation code was committed after it had been tested on outcomes simulated from the inputs, without reading the outcome columns; and the replies were frozen before any outcome was read (Table~\ref{tab:prespec}). This was internal pre-specification, not a public registration. The corrections described in Section~\ref{sec:prespec} were made after the outcomes had been read (commits \texttt{b9fe540} and \texttt{aab4314}, 29 November 2026). The other model families (Section~\ref{sec:families}) were registered after that first evaluation and before any of their runs, and the rule for the interface's own error steps was set before their replies were parsed.

\begin{table}[h]
\centering
\caption{Commits that fixed the analysis before the outcomes were read, and those that fixed the model-family extension before its runs, its parsing and its evaluation.}
\label{tab:prespec}
\small
\begin{tabular}{p{0.6\linewidth}ll}
\toprule
Item & Commit & Time (UTC+8) \\
\midrule
Analysis plan, prompts, parser and data reader & \texttt{479eeb4} & 09 Nov 2026 08:41 \\
Evaluation code, tested on simulated outcomes & \texttt{06c8465} & 09 Nov 2026 10:25 \\
Deviation recorded; replies and parsed models frozen & \texttt{74dc1b9} & 09 Nov 2026 13:04 \\
\addlinespace
\emph{After the first evaluation} & & \\
Other model families registered, with their runners, before any of their runs & \texttt{1adad56} & 29 Nov 2026 10:57 \\
Rule for the Antigravity interface's own error steps, before the new replies were parsed & \texttt{f5c8fc8} & 29 Nov 2026 20:56 \\
Replies of the other families parsed and frozen, before their evaluation & \texttt{a9dd3ed} & 29 Nov 2026 20:58 \\
\bottomrule
\end{tabular}

\end{table}

\end{document}